\pdfoutput=1
\documentclass[10pt,twocolumn,letterpaper]{article}
\usepackage[pagenumbers]{cvpr}
\usepackage{multirow}
\usepackage{fix-cm}

\definecolor{cvprblue}{rgb}{0.21,0.49,0.74}
\usepackage[pagebackref,breaklinks,colorlinks,allcolors=cvprblue]{hyperref}
\def\confName{CVPR}
\def\confYear{2027}

\title{MELD: Efficient Semantic-Aware Multi-Exposure Fusion\\via Large-Model Distillation}

\newcommand{\authorblock}{\parbox[t]{\dimexpr\textwidth-2\tabcolsep\relax}{\centering
{\small Jianfeng Ding$^{1}$, Linfeng Tang$^{1}$, Hao Zhang$^{1}$, Xunpeng Yi$^{1}$, Muhang Cheng$^{1}$, Huabing Zhou$^{2}$, Zhongyuan Wang$^{1,\dagger}$, Jiayi Ma$^{1,\dagger}$\par}
\vspace{2pt}
{\small $^{1}$Wuhan University, Wuhan 430072, China\qquad $^{2}$Wuhan Institute of Technology, Wuhan 430205, China\par}
\vspace{2pt}
{\footnotesize\texttt{\detokenize{{jianfeng0369, linfeng0419, zhpersonalbox, zhouhuabing, jyma2010}@gmail.com}}\par
\texttt{\detokenize{yixunpeng@whu.edu.cn, cmuhang@whu.edu.cn, wzy_hope@163.com}}\par}
\vspace{2pt}
{\footnotesize $^{\dagger}$Corresponding authors: Zhongyuan Wang and Jiayi Ma.\par}}}
\author{\authorblock}

\makeatletter
\patchcmd{\@maketitle}{\vskip .375in}{\vskip 0pt}{}{\TitleSpacingPatchFailed}
\patchcmd{\@maketitle}{\vspace*{24pt}}{\vspace*{8pt}}{}{\TitleSpacingPatchFailed}
\patchcmd{\@maketitle}{\vskip .5em \vspace*{12pt}}{\vskip .5em \vspace*{2.06pt}}{}{\TitleSpacingPatchFailed}
\makeatother

\begin{document}
\maketitle
\begin{abstract}
Existing multi-exposure image fusion (MEF) datasets derive their references from prior algorithms and manual processing, so their quality is bounded by the candidate algorithms and their scale is hard to expand. Meanwhile, current methods struggle to balance fusion quality and runtime efficiency. Large image-generation models produce appealing exposure, tone, and color, but they may hallucinate details and are expensive to run. We propose \textbf{MELD}, which decouples the appearance and content of fused images. A large-model teacher makes the appearance decisions, while local affine rendering helps preserve source structures and details. Specifically, Large-Model Teacher Projection projects the teacher reference onto a joint-exposure grid space and re-renders it at native resolution, yielding pixel-aligned supervision without per-scene manual selection or refinement. Joint-Exposure Grid Fusion predicts the grids from a thumbnail with a Semantic-Aware Grid Predictor, queries them with the luminance of both exposures, and applies local affine transforms at native resolution to fuse exposures while adjusting color and tone. The teacher is used only to build supervision. Experiments on three benchmarks show that MELD inherits the natural appearance of the large model without hallucinated details and ranks first on most perceptual, aesthetic, and fusion metrics. MELD also runs in real time at over 100 FPS for images with a long side of 1024 pixels on a single RTX 3090 GPU, substantially faster than all compared methods.
\end{abstract}

\section{Introduction}
\label{sec:introduction}

\begin{figure}[!t]
    \centering
    \includegraphics[width=\columnwidth]{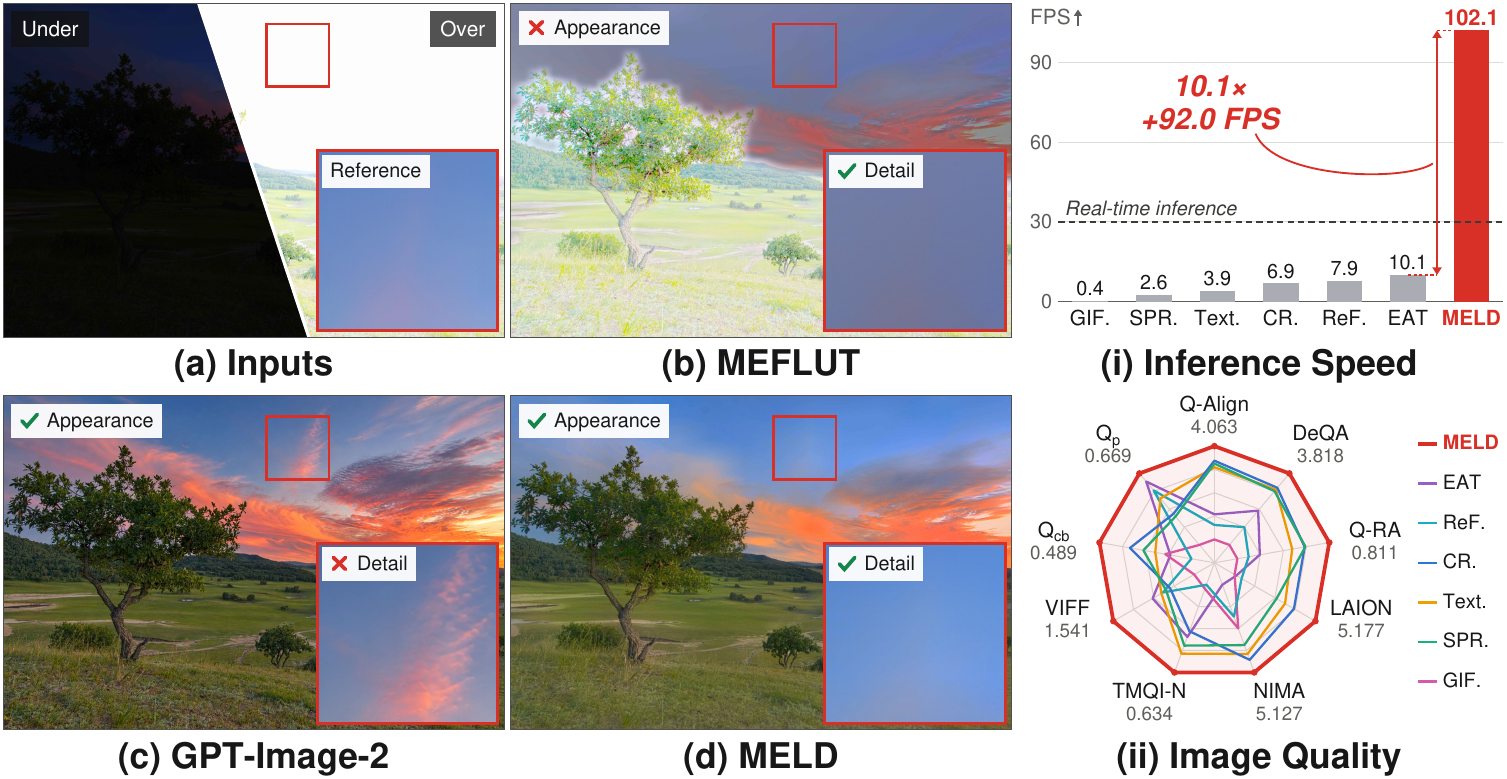}
    \caption{MELD balances appearance and detail in real time. (a) Under- and over-exposed inputs. The Reference inset shows the boxed region in another exposure of the same sequence. (b) MEFLUT keeps details but looks washed out, (c) GPT-Image-2 looks natural but hallucinates clouds, and (d) MELD achieves both. (i) End-to-end FPS at a long side of 1024 pixels on an RTX 3090. (ii) Image quality on MEFB. Higher is better for all metrics.}
    \label{fig:motivation}
\end{figure}

Limited by the dynamic range of camera sensors, a single exposure can rarely retain color and detail in both highlights and shadows (\cref{fig:motivation}(a)). Multi-exposure image fusion (MEF) integrates complementary information from differently exposed images into an image with balanced exposure and clear details for standard displays~\cite{zhang2021mefb}. As sensor resolution continues to increase, MEF methods must not only render natural brightness, color, and contrast but also process high-resolution images at low computational cost for smartphone photography and action cameras.

Existing methods remain limited in both the source of supervision and the fusion scheme. For supervision, SICE~\cite{cai2018sice} selects references from the results of 13 algorithms, while MEFLUT~\cite{jiang2023meflut} votes over the results of 14 algorithms, has the winners refined by professionals, and labels only 155 test scenes. Such references are essentially the best results of prior methods, so supervision is capped by the candidate algorithms, whose brightness imbalance, color distortion, and low contrast are passed on to the model. Manual selection and refinement are also costly and hard to scale, and the reference style varies across scenes. For the fusion scheme, quality and efficiency are hard to balance~\cite{cmvf2026ding}. Methods based on weight maps or look-up tables (LUTs)~\cite{ma2020mefnet,jiang2023meflut} are fast, but their output is merely a per-pixel weighted average of the inputs, so they cannot adapt color and tone to the scene. Consequently, MEFLUT looks washed out despite preserving details (\cref{fig:motivation}(b)). Other recent methods often incur much higher computational cost. For example, the methods compared in \cref{fig:motivation}(i) fall well short of real-time speed at a long side of 1024 pixels. Despite this cost, their perceptual and fusion quality remains limited (\cref{fig:motivation}(ii)).

Inspired by NatureFusion~\cite{ding2026naturefusion}, we use a large image-generation model as a teacher and construct supervision from its outputs. As shown in \cref{fig:motivation}(c), GPT-Image-2 produces a harmonious appearance but hallucinates clouds absent from the source images, so its output cannot serve as a target directly. Our key insight is that \emph{the appearance and content of a fused image can be obtained separately}. Appearance decisions such as exposure, tone, and color can be extracted from the teacher, while scene structure and high-frequency details are still taken from the inputs. These decisions vary smoothly with spatial position and with the luminance of the two exposures. Therefore, they can be approximated by local color mappings. Under such mappings, each output pixel is an affine transform of the co-located input pixels, which helps suppress hallucinated content. The mappings can also be estimated at low resolution regardless of image size, so inference is highly efficient.

Based on this insight, we propose MELD, whose supervision pipeline and fusion network share the same joint-exposure grid renderer. For supervision, we register the two input exposures and let GPT-Image-2 generate a fused reference. Large-Model Teacher Projection fits joint-exposure grids that reproduce this reference from the inputs, and rendering the inputs through these grids at native resolution produces the target. After automatic quality control filters out unreliable samples, we obtain supervision for 1315 scenes from SICE and MEFLUT without per-scene manual work. For fusion, our Joint-Exposure Grid Fusion framework predicts the grids from a fixed-size thumbnail with a Semantic-Aware Grid Predictor. At native resolution, each pixel queries the grids with the luminance of both exposures and applies the resulting affine transform, performing exposure fusion and color and tone adjustment in one step. As a result, MELD preserves both appearance and detail (\cref{fig:motivation}(d)), runs in real time and about 10$\times$ faster than the fastest method in \cref{fig:motivation}(i), and leads the compared methods on all nine metrics (\cref{fig:motivation}(ii)).

Our main contributions are as follows.
\begin{itemize}
\item We propose Large-Model Teacher Projection, which converts the teacher's appearance decisions into native-resolution supervision pixel-aligned with the inputs.
\item We propose the Joint-Exposure Grid Fusion framework, which predicts grids on a thumbnail, then fuses exposures while adjusting color and tone at native resolution.
\item We design a Semantic-Aware Grid Predictor that complements photometric features with frozen semantic features, so that the local mappings adapt to regional content.
\end{itemize}

\section{Related Work}
\label{sec:related_work}

\subsection{Multi-Exposure Image Fusion}
\label{subsec:rw_mef}

No-reference methods construct losses from quality metrics or physical priors. DeepFuse~\cite{prabhakar2017deepfuse} uses the no-reference quality metric MEF-SSIM as its loss, while Retinex-MEF~\cite{bai2025retinexmef} follows Retinex theory and constrains differently exposed images to share the same reflectance component. MTIF~\cite{tang2026mtif} further feeds multi-grained text descriptions into the fusion network to provide additional semantic guidance. None of these constraints directly specifies the preferred tone and color of the fused image, whereas MELD learns such appearance decisions from a large-model teacher.

\subsection{Generative Priors}
\label{subsec:rw_generative}

UltraFusion~\cite{chen2025ultrafusion} builds on Stable Diffusion and recovers overexposed regions through diffusion-based inpainting guided by the underexposed image. Diff-MEF~\cite{xu2026diffmef} embeds text prompts and segmentation information into a conditional diffusion process. LIIFusion~\cite{han2026liifusion} runs the diffusion model only at low resolution and then performs refinement with an implicit function conditioned on the high-resolution source images. NatureFusion~\cite{ding2026naturefusion} obtains supervision from a large model for infrared and visible image fusion, and performs fusion with a generative model at inference time. Unlike these methods, whose inference-time generation is costly and may hallucinate content, MELD uses the generative model only to construct supervision and performs real-time fusion with local affine transforms.

\subsection{Efficient Image Fusion}
\label{subsec:rw_grid}

Su et al.~\cite{su2025distilled} distill 3D LUTs for ultra-high-definition MEF, and LGABL~\cite{wang2024lgabl} fuses 4K images in real time with bilateral grids. HDRNet~\cite{gharbi2017deep} predicts a low-resolution grid of affine coefficients and slices it at native resolution with a guidance map learned from the single input image. Such a single guidance value can hardly separate the luminance combinations of two exposures, whereas MELD queries the grids with the luminance of both exposures to fuse them and adjust color and tone in one step.

\section{Method}
\label{sec:method}

\begin{figure*}[t]
    \centering
    \includegraphics[width=\textwidth]{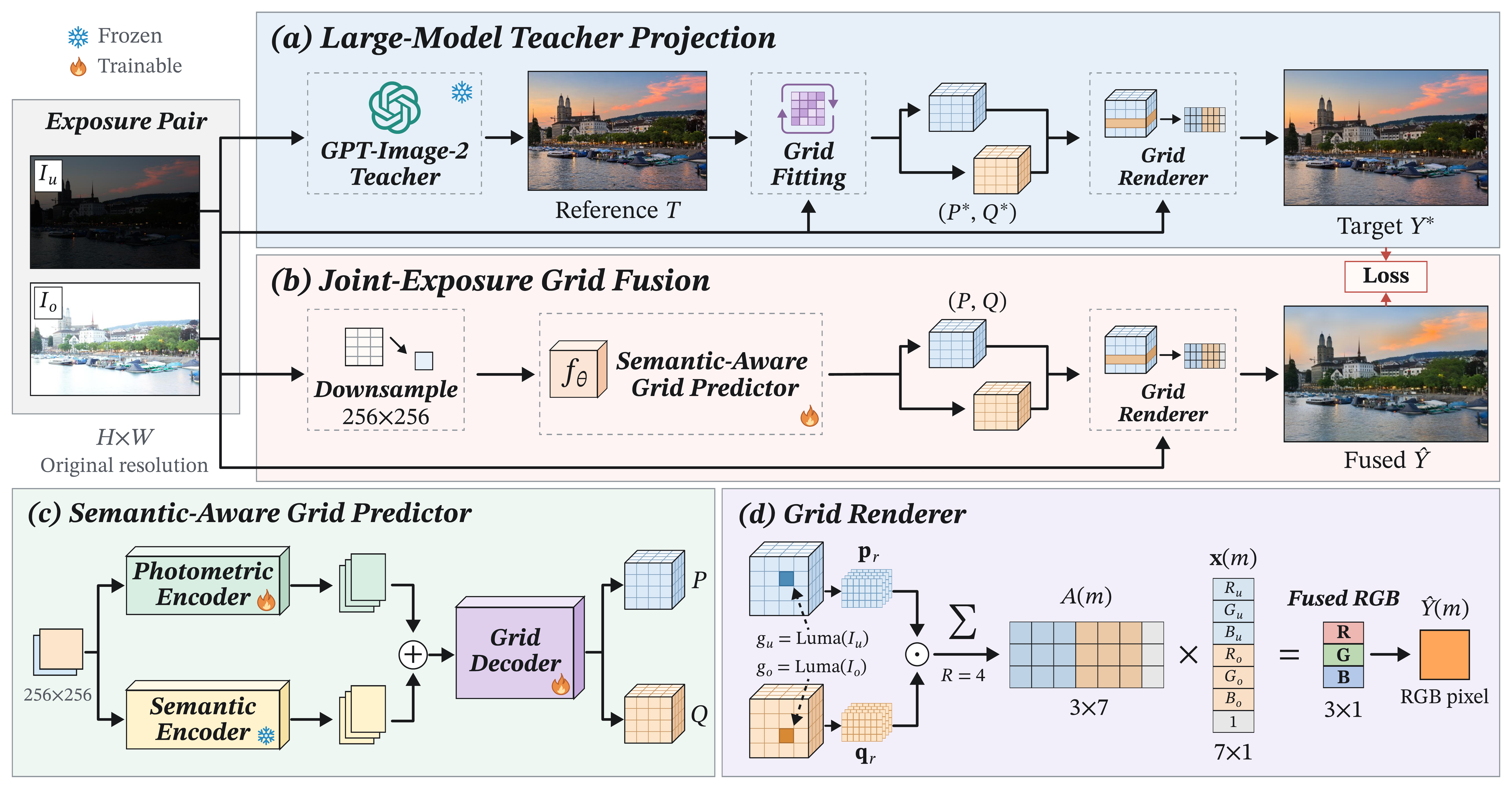}
    \caption{Overview of MELD. Snowflake and flame icons denote frozen and trainable modules, respectively.}
    \label{fig:pipeline}
\end{figure*}

Given underexposed and overexposed images $I_u,I_o\in[0,1]^{H\times W\times3}$ of height $H$ and width $W$, MELD aims to fuse their complementary information into an image with balanced exposure and clear details. As shown in \cref{fig:pipeline}, the method consists of two stages. In the supervision construction stage, the reference image generated by a large model is projected onto the output space defined by the input exposure pair and the Grid Renderer, yielding the supervision target $Y^*$. In the model training stage, we train the Semantic-Aware Grid Predictor $f_\theta$ with parameters $\theta$. At inference, it predicts joint-exposure grids $(P,Q)$ from the $256\times256$ input thumbnails $\bar I_u,\bar I_o$, and the Grid Renderer $\mathcal R$ then produces the fused image $\hat Y$ at native resolution as
\begin{equation}
\hat Y=\mathcal R\big(f_\theta(\bar I_u,\bar I_o);\,I_u,I_o\big).
\label{eq:method_overview}
\end{equation}

\subsection{Large-Model Teacher Projection}
\label{subsec:teacher_projection}

We extract only the appearance from the teacher and still take pixels from the inputs (\cref{fig:pipeline}(a)).

\noindent\textbf{Teacher reference.} We first resize both exposures to a long side of 1536 pixels, yielding the underexposed input $\tilde I_u$ and the overexposed input $\tilde I_o$. We then feed them into the frozen GPT-Image-2 and prompt it to take highlight details from $\tilde I_u$ and shadow details from $\tilde I_o$, generating a well-exposed fused image while keeping the scene layout, objects, and textures unchanged. Since the teacher output may be slightly misaligned with the inputs, we align it to the coordinate frame of $\tilde I_u,\tilde I_o$ to obtain the reference image $T$.

\noindent\textbf{Grid fitting.} For each scene, we fit a set of grids $(P,Q)$ such that the Grid Renderer $\mathcal R$ (\cref{subsec:grid_fusion}), applied to $\tilde I_u,\tilde I_o$, approximates $T$. Denoting the RGB residual at pixel $m$ as $E_m=\mathcal R(P,Q;\tilde I_u,\tilde I_o)(m)-T(m)$, we solve
\begin{equation}
(P^*,Q^*)=\arg\min_{P,Q}\frac{\sum_m w_m\,\rho\big(\|E_m\|_2^2\big)}{\sum_m w_m}+\lambda_{\mathrm{fit}}\Omega,
\label{eq:teacher_projection}
\end{equation}
where $w_m\in\{0,1\}$ is a pixel weight that equals 1 only if pixel $m$ lies within the valid region after alignment and at least one exposure is neither saturated nor too dark there, so that the mapping is determined only by reliable observations. $\rho(s)=\log(1+s/c^2)$ is the Cauchy penalty applied to the squared residual $s$, which suppresses residuals caused by local misalignment or content changes of the teacher, and $c$ is a scale parameter. $\Omega$ is the mean squared first-order difference of $P$ and $Q$ along the two spatial axes and the luminance axis, which provides a smoothness constraint for grid cells with few observations, and $\lambda_{\mathrm{fit}}$ is its weight.

\noindent\textbf{Target rendering.} Since the grids are defined in normalized coordinates, the grids fitted at low resolution can be applied directly to the native-resolution inputs, yielding the target $Y^*=\mathrm{clip}\big(\mathcal R(P^*,Q^*;I_u,I_o),0,1\big)$. The target $Y^*$ inherits the exposure and color of the teacher, while each pixel remains a local affine combination of the inputs. It is therefore pixel-aligned with the inputs and available at their native resolution.

\subsection{Joint-Exposure Grid Fusion}
\label{subsec:grid_fusion}

\noindent\textbf{Joint-exposure grids.} During multi-exposure fusion, which exposure a pixel should draw more from depends on its brightness in the two images. Inspired by bilateral grids~\cite{gharbi2017deep}, we therefore query the coefficients with the luminance of both exposures. Let $g_u(m)$ and $g_o(m)$ denote the luminance of $I_u$ and $I_o$ at pixel $m$. Each of the grids $P$ and $Q$ contains $R$ components defined over 2D space and 1D luminance, and each grid cell stores a $3\times7$ coefficient matrix. At the normalized spatial coordinates of $m$, we trilinearly interpolate the $r$-th components $P_r$ and $Q_r$ with $g_u(m)$ and $g_o(m)$, respectively, to obtain $p_r(m)$ and $q_r(m)$, and combine them into the affine coefficient matrix
\begin{equation}
A(m)=\sum_{r=1}^{R}p_r(m)\odot q_r(m),
\label{eq:joint_coefficients}
\end{equation}
where $\odot$ denotes element-wise multiplication. The spatial dimensions of the grids allow pixels with the same luminance to adopt different mappings in different regions. We set $R=4$ and divide each luminance axis into 8 bins. The network outputs grids with a fixed spatial size of $16\times16$.

\noindent\textbf{Semantic-aware grid prediction.} The predictor $f_\theta$ extracts both photometric and semantic features (\cref{fig:pipeline}(c)). The photometric encoder takes the channel-wise concatenation of $\bar I_u$ and $\bar I_o$ as input and progressively downsamples it to $16\times16$. The semantic encoder adopts a frozen CLIP RN50~\cite{radford2021clip} to encode $\bar I_u$ and $\bar I_o$ separately, producing $16\times16$ semantic features that match the spatial resolution of the grids. The two semantic features are concatenated along the channel dimension, projected by a zero-initialized $1\times1$ convolution, and added to the photometric features. The grid decoder extracts a scene-level vector with a global branch and broadcasts it spatially before outputting $(P,Q)$.

\noindent\textbf{Native-resolution rendering.} As shown in \cref{fig:pipeline}(d), let $\mathbf x(m)=[I_u(m)^\top,I_o(m)^\top,1]^\top\in\mathbb R^7$. The renderer outputs each pixel as
\begin{equation}
\hat Y(m)=A(m)\,\mathbf x(m).
\label{eq:grid_rendering}
\end{equation}
The Grid Renderer $\mathcal R(P,Q;I_u,I_o)$ is thus defined by \cref{eq:joint_coefficients,eq:grid_rendering}. Since the matrix $A(m)$ determines the contributions of both inputs at once, a single affine transform fuses exposures while adjusting color and tone.

\subsection{Loss Functions}
\label{subsec:training}

The decoupled design allows training without rendering full images. In each iteration, we randomly crop a scene window, predict grids from the thumbnail of the window, and render only a $512\times512$ crop $\hat Y_c$ within the window at the resolution of the training image, which is compared with the corresponding region $Y^*_c$ of the target. This matches inference, where grids are predicted from a thumbnail and rendering is performed at native resolution. The crop loss is
\begin{equation}
\mathcal L_{\mathrm{crop}}=\|\hat Y_c-Y^*_c\|_1+\lambda_{\mathrm{lp}}\,\mathcal L_{\mathrm{LPIPS}}(\hat Y_c,Y^*_c),
\label{eq:crop_loss}
\end{equation}
where LPIPS~\cite{zhang2018lpips} enforces perceptual consistency. Since the crop covers only a local region and cannot constrain the brightness and tone of the whole scene window, we also render the entire window at low resolution with the same grids to obtain $\hat Y_\downarrow$, compare it with the equally downsampled target $Y^*_\downarrow$, and apply the global loss
\begin{equation}
\begin{aligned}
\mathcal L_{\mathrm{glob}}={}&\|\hat Y_\downarrow-Y^*_\downarrow\|_1+\big|\mu(\hat Y_\downarrow)-\mu(Y^*_\downarrow)\big|\\
&+\textstyle\sum_{\phi}\big|\phi(\hat Y_\downarrow)-\phi(Y^*_\downarrow)\big|,
\end{aligned}
\label{eq:global_loss}
\end{equation}
where $\mu$ is the mean pixel value over the whole window and constrains the overall brightness. The sum runs over two statistics $\phi$, namely local contrast and colorfulness~\cite{hasler2003colorfulness}, where local contrast is the mean luminance standard deviation within $15\times15$ neighborhoods. Pixel-wise regression tends to produce flat, washed-out results, whereas the statistics-matching terms directly constrain the overall contrast and colorfulness of the window. In addition, we apply a PatchGAN discriminator~\cite{isola2017image} with spectral normalization to the crops, using a hinge adversarial loss $\mathcal L_{\mathrm{adv}}$. The total loss is
\begin{equation}
\mathcal L=\mathcal L_{\mathrm{crop}}+\mathcal L_{\mathrm{glob}}+\lambda_{\mathrm{adv}}\mathcal L_{\mathrm{adv}}.
\label{eq:total_loss}
\end{equation}

\section{Experiments}
\label{sec:experiments}

\subsection{Experimental Setup}
\label{subsec:setup}

\begin{figure*}[!t]
    \centering
    \includegraphics[width=\textwidth]{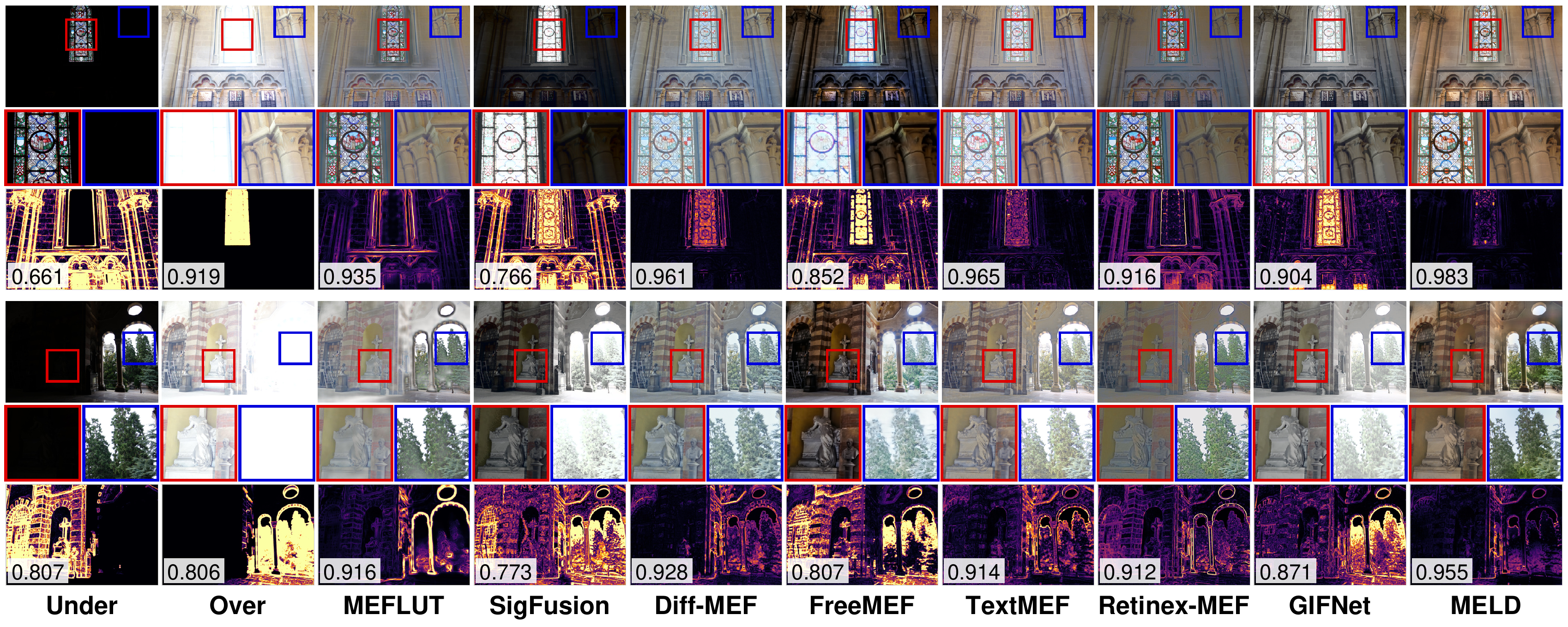}
    \caption{Qualitative comparison on SICE. Heatmaps show local 1 $-$ MEF-SSIM, where brighter regions indicate larger structural distortion. Numbers in the lower-left corners are MEF-SSIM, where higher is better.}
    \label{fig:qualitative_sice}
\end{figure*}

\begin{table*}[!t]
    \centering
    \caption{Perceptual quality comparison on SICE, MEFLUT, and MEFB. Arrows indicate whether higher or lower values are better. The best and second-best mean values on each dataset are shown in bold red and underlined blue, respectively.}
    \label{tab:perceptual-quality}
    \resizebox{\textwidth}{!}{%
        \begin{minipage}{6.875in}
            \fontencoding{OT1}\fontfamily{ptm}\selectfont
            \begingroup
            \definecolor{BenchBest}{RGB}{200,0,0}
            \definecolor{BenchSecond}{RGB}{0,0,200}
            \fontsize{8}{10}\selectfont
            \setlength{\tabcolsep}{0.6pt}
            \renewcommand{\arraystretch}{1.10}
            \begin{tabular*}{\linewidth}{@{}l@{\extracolsep{\fill}}*{15}{c}@{}}
            \toprule
            \multirow{2}{*}{Method} & \multicolumn{5}{c}{SICE} & \multicolumn{5}{c}{MEFLUT} & \multicolumn{5}{c}{MEFB} \\
            \cmidrule(lr){2-6}\cmidrule(lr){7-11}\cmidrule(lr){12-16}
             & Q-Align$\uparrow$ & DeQA$\uparrow$ & Q-RA$\uparrow$ & AF-NR$\downarrow$ & T-NR$\uparrow$ & Q-Align$\uparrow$ & DeQA$\uparrow$ & Q-RA$\uparrow$ & AF-NR$\downarrow$ & T-NR$\uparrow$ & Q-Align$\uparrow$ & DeQA$\uparrow$ & Q-RA$\uparrow$ & AF-NR$\downarrow$ & T-NR$\uparrow$ \\
            \midrule
            MEFLUT & 3.122 & 3.207 & 0.708 & -0.930 & 0.651 & 3.724 & 3.745 & 0.762 & -0.981 & 0.678 & 3.340 & 3.334 & 0.599 & -0.986 & 0.671 \\
            TextMEF & 4.085 & 3.926 & 0.851 & -0.977 & 0.729 & 3.908 & 3.819 & 0.821 & -0.943 & \textcolor{BenchSecond}{\underline{0.705}} & 3.902 & 3.653 & 0.724 & -1.114 & \textcolor{BenchSecond}{\underline{0.705}} \\
            Retinex-MEF & 3.342 & 3.233 & 0.662 & -0.923 & 0.674 & 3.761 & 3.556 & 0.730 & -0.919 & 0.636 & 3.450 & 3.303 & 0.648 & -0.961 & 0.646 \\
            GIFNet & 3.804 & 3.493 & 0.740 & -0.927 & 0.644 & 3.856 & 3.667 & 0.705 & -0.965 & 0.648 & 3.349 & 3.084 & 0.595 & -0.930 & 0.613 \\
            EAT & 3.416 & 3.294 & 0.693 & -0.927 & 0.651 & 3.877 & 3.752 & 0.774 & \textcolor{BenchSecond}{\underline{-0.984}} & 0.664 & 3.541 & 3.436 & 0.648 & -1.002 & 0.647 \\
            SigFusion & 3.672 & 3.298 & 0.685 & -0.914 & 0.563 & 3.374 & 3.241 & 0.612 & -0.934 & 0.548 & 3.014 & 2.697 & 0.518 & -0.869 & 0.519 \\
            TITA & 3.324 & 3.014 & 0.601 & -0.921 & 0.558 & 3.849 & 3.681 & 0.741 & -0.978 & 0.618 & 3.260 & 3.024 & 0.524 & -0.983 & 0.572 \\
            CRMEF & 4.185 & 3.913 & \textcolor{BenchSecond}{\underline{0.868}} & -0.992 & \textcolor{BenchSecond}{\underline{0.741}} & \textcolor{BenchSecond}{\underline{4.080}} & \textcolor{BenchSecond}{\underline{3.848}} & \textcolor{BenchSecond}{\underline{0.832}} & -0.971 & \textcolor{BenchBest}{\textbf{0.713}} & \textcolor{BenchSecond}{\underline{3.952}} & \textcolor{BenchSecond}{\underline{3.671}} & 0.753 & -1.082 & 0.693 \\
            SPRFusion & \textcolor{BenchSecond}{\underline{4.258}} & \textcolor{BenchSecond}{\underline{3.978}} & 0.867 & \textcolor{BenchSecond}{\underline{-1.013}} & 0.699 & 3.956 & 3.739 & 0.791 & -0.963 & 0.661 & 3.930 & 3.636 & \textcolor{BenchSecond}{\underline{0.755}} & \textcolor{BenchBest}{\textbf{-1.137}} & 0.663 \\
            ReFusion & 3.196 & 3.043 & 0.691 & -0.892 & 0.623 & 3.951 & 3.755 & 0.806 & -0.979 & 0.661 & 3.460 & 3.267 & 0.622 & -0.955 & 0.625 \\
            \midrule
            \textbf{MELD} & \textcolor{BenchBest}{\textbf{4.270}} & \textcolor{BenchBest}{\textbf{4.051}} & \textcolor{BenchBest}{\textbf{0.912}} & \textcolor{BenchBest}{\textbf{-1.037}} & \textcolor{BenchBest}{\textbf{0.745}} & \textcolor{BenchBest}{\textbf{4.198}} & \textcolor{BenchBest}{\textbf{3.971}} & \textcolor{BenchBest}{\textbf{0.865}} & \textcolor{BenchBest}{\textbf{-1.017}} & 0.704 & \textcolor{BenchBest}{\textbf{4.063}} & \textcolor{BenchBest}{\textbf{3.818}} & \textcolor{BenchBest}{\textbf{0.811}} & \textcolor{BenchSecond}{\underline{-1.119}} & \textcolor{BenchBest}{\textbf{0.715}} \\
            \bottomrule
            \end{tabular*}
            \endgroup
        \end{minipage}%
    }
\end{table*}

\begin{figure*}[!t]
    \centering
    \includegraphics[width=\textwidth]{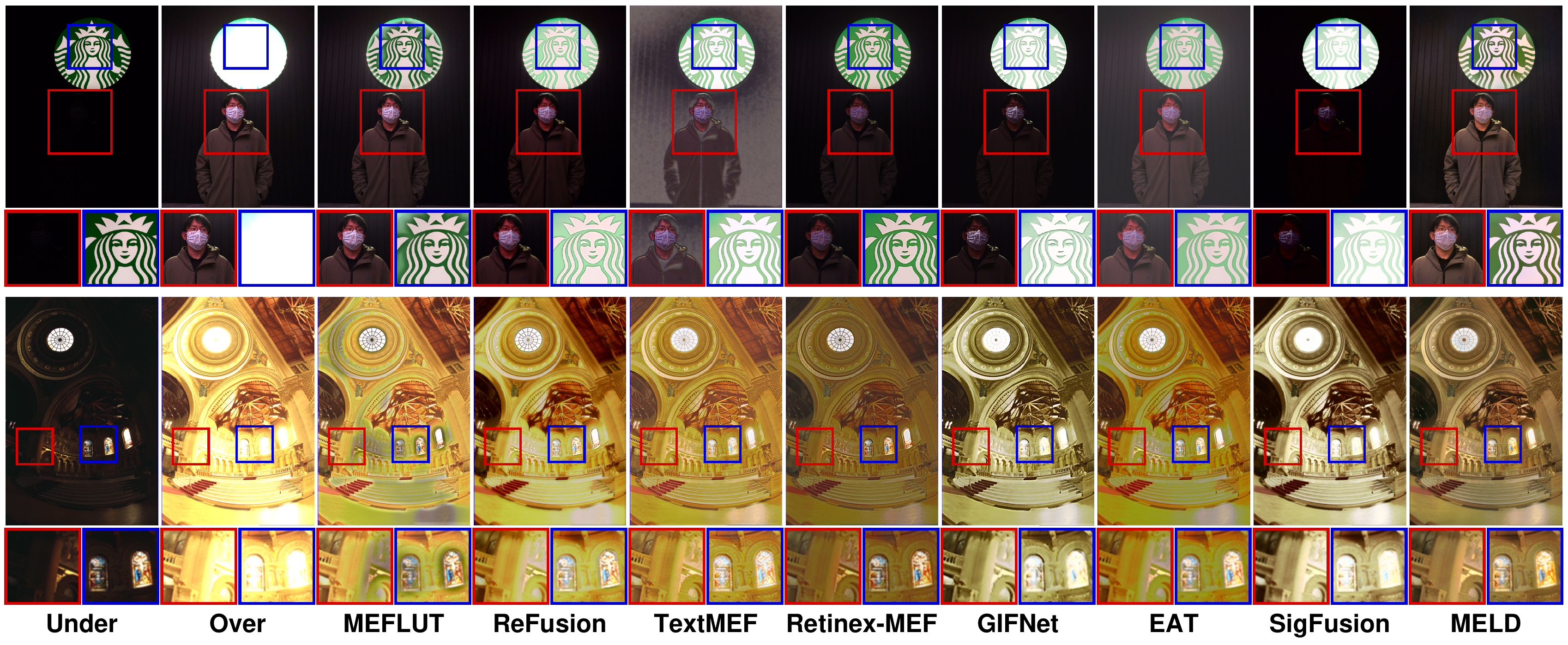}
    \caption{Qualitative comparison on MEFLUT (top) and MEFB (bottom).}
    \label{fig:qualitative_meflut_mefb}
\end{figure*}

\begin{table*}[!t]
    \centering
    \caption{Comparison of aesthetics and visual appeal on SICE, MEFLUT, and MEFB, where higher is better for all metrics. The best and second-best mean values on each dataset are shown in bold red and underlined blue, respectively.}
    \label{tab:aesthetics-appearance}
    \resizebox{\textwidth}{!}{%
        \begin{minipage}{6.875in}
            \fontencoding{OT1}\fontfamily{ptm}\selectfont
            \begingroup
            \definecolor{BenchBest}{RGB}{200,0,0}
            \definecolor{BenchSecond}{RGB}{0,0,200}
            \fontsize{8}{10}\selectfont
            \setlength{\tabcolsep}{0.6pt}
            \renewcommand{\arraystretch}{1.10}
            \begin{tabular*}{\linewidth}{@{}l@{\extracolsep{\fill}}*{15}{c}@{}}
            \toprule
            \multirow{2}{*}{Method} & \multicolumn{5}{c}{SICE} & \multicolumn{5}{c}{MEFLUT} & \multicolumn{5}{c}{MEFB} \\
            \cmidrule(lr){2-6}\cmidrule(lr){7-11}\cmidrule(lr){12-16}
             & NIMA$\uparrow$ & LAION$\uparrow$ & T-IAA$\uparrow$ & TMQI-N$\uparrow$ & NIQMC$\uparrow$ & NIMA$\uparrow$ & LAION$\uparrow$ & T-IAA$\uparrow$ & TMQI-N$\uparrow$ & NIQMC$\uparrow$ & NIMA$\uparrow$ & LAION$\uparrow$ & T-IAA$\uparrow$ & TMQI-N$\uparrow$ & NIQMC$\uparrow$ \\
            \midrule
            MEFLUT & \textcolor{BenchSecond}{\underline{5.104}} & 4.930 & \textcolor{BenchBest}{\textbf{5.305}} & 0.293 & 4.646 & 4.888 & 4.721 & 4.919 & 0.592 & 4.706 & 4.958 & 4.933 & \textcolor{BenchSecond}{\underline{4.959}} & 0.487 & 4.757 \\
            TextMEF & 4.939 & 5.227 & 5.013 & 0.565 & 4.940 & 4.811 & 4.779 & 4.867 & \textcolor{BenchBest}{\textbf{0.698}} & 5.034 & 5.034 & 5.076 & 4.882 & \textcolor{BenchSecond}{\underline{0.573}} & 5.055 \\
            Retinex-MEF & 4.877 & 5.037 & 4.777 & 0.361 & 3.925 & 4.904 & 4.694 & 4.752 & 0.435 & 4.410 & 4.807 & 4.899 & 4.630 & 0.432 & 4.448 \\
            GIFNet & 5.020 & 5.166 & 4.920 & 0.430 & 5.080 & \textcolor{BenchSecond}{\underline{5.082}} & 4.826 & 4.905 & 0.486 & 5.047 & 4.906 & 4.908 & 4.621 & 0.362 & 5.009 \\
            EAT & 4.720 & 5.027 & 4.737 & 0.364 & 4.112 & 4.784 & 4.762 & 4.729 & 0.600 & 4.594 & 4.685 & 4.914 & 4.573 & 0.518 & 4.616 \\
            SigFusion & 4.999 & 5.173 & 4.891 & 0.432 & \textcolor{BenchBest}{\textbf{5.191}} & 4.980 & 4.739 & 4.786 & 0.393 & 4.816 & 4.791 & 4.858 & 4.521 & 0.318 & 4.814 \\
            TITA & 4.864 & 5.051 & 4.748 & 0.066 & 4.579 & 4.869 & 4.787 & 4.722 & 0.296 & \textcolor{BenchSecond}{\underline{5.066}} & 4.723 & 4.910 & 4.474 & 0.176 & 4.781 \\
            CRMEF & 4.991 & 5.239 & 5.022 & 0.592 & 4.781 & 4.987 & \textcolor{BenchSecond}{\underline{4.869}} & \textcolor{BenchSecond}{\underline{5.040}} & 0.616 & 5.054 & \textcolor{BenchSecond}{\underline{5.064}} & \textcolor{BenchSecond}{\underline{5.106}} & 4.889 & 0.500 & 5.099 \\
            SPRFusion & 4.900 & \textcolor{BenchSecond}{\underline{5.240}} & 5.019 & \textcolor{BenchSecond}{\underline{0.603}} & 5.003 & 4.816 & 4.763 & 4.837 & 0.620 & 5.054 & 4.989 & 5.047 & 4.825 & 0.547 & \textcolor{BenchSecond}{\underline{5.140}} \\
            ReFusion & 4.777 & 5.003 & 4.818 & 0.212 & 4.734 & 4.881 & 4.756 & 4.812 & 0.549 & 5.016 & 4.846 & 4.931 & 4.709 & 0.349 & 4.965 \\
            \midrule
            \textbf{MELD} & \textcolor{BenchBest}{\textbf{5.185}} & \textcolor{BenchBest}{\textbf{5.358}} & \textcolor{BenchSecond}{\underline{5.187}} & \textcolor{BenchBest}{\textbf{0.632}} & \textcolor{BenchSecond}{\underline{5.121}} & \textcolor{BenchBest}{\textbf{5.159}} & \textcolor{BenchBest}{\textbf{4.908}} & \textcolor{BenchBest}{\textbf{5.050}} & \textcolor{BenchSecond}{\underline{0.633}} & \textcolor{BenchBest}{\textbf{5.188}} & \textcolor{BenchBest}{\textbf{5.127}} & \textcolor{BenchBest}{\textbf{5.177}} & \textcolor{BenchBest}{\textbf{4.991}} & \textcolor{BenchBest}{\textbf{0.634}} & \textcolor{BenchBest}{\textbf{5.192}} \\
            \bottomrule
            \end{tabular*}
            \endgroup
        \end{minipage}%
    }
\end{table*}

\noindent\textbf{Datasets and implementation.} We train on 473 scenes from SICE~\cite{cai2018sice} and 802 scenes from MEFLUT~\cite{jiang2023meflut}, and hold out another 40 SICE scenes for validation. The test sets consist of 56, 155, and 100 scenes from SICE, MEFLUT, and MEFB~\cite{zhang2021mefb}, respectively, and MEFB is not used for training. The main comparison is conducted on the original exposures without additional registration, and MELD is also trained on the original exposures. For ablations, both training and testing use registered exposures, and evaluation uses only scenes whose targets pass quality control. The long side of test inputs is at most 1024 pixels, and two-exposure methods always take the darkest and brightest exposures of each scene.

\noindent\textbf{Compared methods.} The quantitative main comparison includes 10 methods, namely MEFLUT~\cite{jiang2023meflut}, TextMEF~\cite{liu2025textmef}, Retinex-MEF~\cite{bai2025retinexmef}, GIFNet~\cite{cheng2025gifnet}, EAT~\cite{tang2025eat}, SigFusion~\cite{wang2026sigfusion}, TITA~\cite{hu2025tita}, CRMEF~\cite{liu2024crmef}, SPRFusion~\cite{liu2026sprfusion}, and ReFusion~\cite{bai2025refusion}. The qualitative comparison on SICE additionally includes Diff-MEF~\cite{xu2026diffmef} and FreeMEF~\cite{qu2026freemef}.

\noindent\textbf{Evaluation metrics.} Perceptual quality is measured by Q-Align~\cite{wu2024qalign}, DeQA-Score~\cite{you2025deqa} (DeQA), Q-ReAlign-Pro (Q-RA), A-FINE naturalness~\cite{chen2025afine} (AF-NR), and TOPIQ-NR~\cite{chen2024topiq} (T-NR). Aesthetics and visual appeal are measured by NIMA~\cite{talebi2018nima}, the LAION aesthetic predictor, TOPIQ-IAA (T-IAA), TMQI naturalness~\cite{yeganeh2013tmqi} (TMQI-N), and NIQMC~\cite{gu2017niqmc}. Fusion metrics include entropy (EN), summed two-source VIF (VIFF)~\cite{sheikh2006vif}, $Q_{\mathrm{cb}}$~\cite{chen2009qcb}, $Q_{\mathrm{p}}$~\cite{zhao2007qp}, and MEF-SSIM~\cite{ma2015mefssim}. For ablations, we additionally use MUSIQ~\cite{ke2021musiq}, LIQE~\cite{zhang2023liqe}, BRISQUE~\cite{mittal2012brisque}, CLIP-IQA~\cite{wang2023clipiqa} (CLIP-N, CLIP-Col., CLIP-Con.), PSNR, LPIPS~\cite{zhang2018lpips}, CIEDE2000~\cite{sharma2005ciede2000} ($\Delta E_{00}$), and absolute deviations of mean luminance and colorfulness~\cite{hasler2003colorfulness} ($|\Delta Y|$, $|\Delta C|$). Data splits, implementation settings, baseline configurations, and metric definitions are in the supplementary material.

\subsection{Comparison with Existing Methods}
\label{subsec:comparison}

\noindent\textbf{Qualitative comparisons.} We show two scenes from SICE in \cref{fig:qualitative_sice}. In FreeMEF and GIFNet, the stained-glass windows are severely overexposed and the tree canopy is nearly white. Diff-MEF fades the colors of the stained glass and gives the tree canopy a bluish cast. SigFusion renders the windows and tree canopy whitish while leaving the columns and statues dark. MEFLUT and TextMEF look washed out overall, while Retinex-MEF leaves the columns and statues too dark. In contrast, MELD brightens the shadows while preserving the stained-glass patterns and the green of the tree canopy, with low structural distortion in the heatmaps. Its MEF-SSIM scores on the two scenes are 0.983 and 0.955, both the highest. Querying the grids with the luminance of both exposures lets MELD take highlights mainly from the underexposed image and shadows from the overexposed one. Its per-pixel affine transforms help retain the structures and details of the source images. We further show results on MEFLUT and MEFB in \cref{fig:qualitative_meflut_mefb}, where MEFB is not used for training. ReFusion leaves the person dim and introduces a yellow-green cast indoors. MELD clearly presents the person, the signboard patterns, and the stained-glass colors, and keeps a natural warm tone indoors.

\begin{figure*}[!tbp]
    \centering
    \includegraphics[width=\textwidth,trim=0 3bp 0 0,clip]{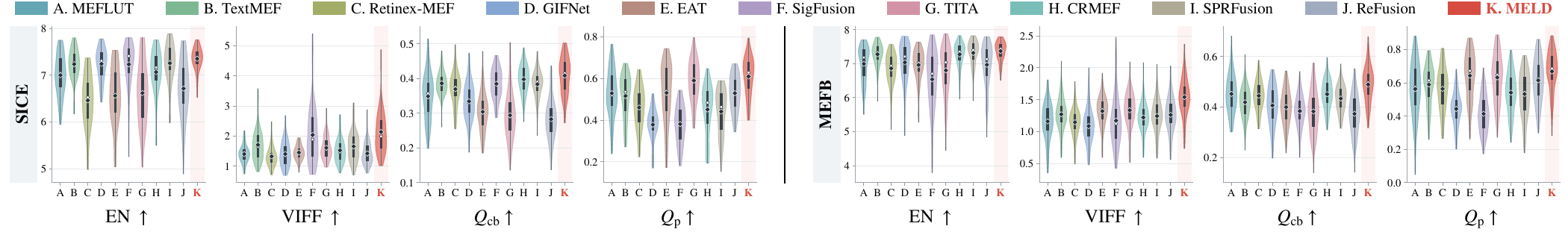}
    \caption{Per-scene distributions of fusion metrics on SICE (left) and MEFB (right). Diamonds mark means; white dots mark medians.}
    \label{fig:fusion_quality}
\end{figure*}

\noindent\textbf{Quantitative comparisons.} We compare perceptual quality in \cref{tab:perceptual-quality} and aesthetics and visual appeal in \cref{tab:aesthetics-appearance} on the three test sets. MELD ranks first in 13 and 12 of the 15 entries, respectively. We show the per-scene distributions of fusion metrics on SICE and MEFB in \cref{fig:fusion_quality}. MELD achieves the highest mean EN, VIFF, $Q_{\mathrm{cb}}$, and $Q_{\mathrm{p}}$ on both datasets, with the largest gains in VIFF and $Q_{\mathrm{cb}}$ on MEFB.

\enlargethispage{-4.85pt}
\vspace{-4.85pt}
\subsection{Ablation Studies}
\label{subsec:ablation}

MELD denotes the full model under the corresponding experimental setting. Each variant changes only the analyzed component and keeps all other settings unchanged.

\noindent\textbf{Supervision source.} We compare four supervision targets in \cref{tab:ablation_supervision}. All variants share the same network and training settings, are trained only on the SICE training set, and are evaluated on its test set. Variants (a) to (d) are supervised by the SICE labels, the registered teacher outputs, targets projected at the teacher output size (about 1.57 megapixels) and then upsampled, and our targets obtained by applying the same projected grids to the native-resolution inputs (typically about 12 megapixels), respectively. Since the variants use different supervision targets, we evaluate image quality (MUSIQ, BRISQUE), naturalness (CLIP-N), and fidelity to the inputs (VIFF). Variant (b) outperforms (a) on all four metrics. Variant (c) achieves slightly higher naturalness than (b) but falls behind it on the other three metrics. Variant (d) is the best on every metric, showing that projection must be combined with native-resolution rendering.

\begin{table}[!tbp]
\centering
\caption{Ablation of supervision sources on SICE. Proj. indicates whether projection is used, and Res. is the grid rendering resolution, where Low and Native denote the teacher resolution and the native input resolution, respectively. Best results are in bold red.}
\label{tab:ablation_supervision}
\resizebox{\columnwidth}{!}{%
\begin{minipage}{3.25in}
\fontencoding{OT1}\fontfamily{ptm}\selectfont
\begingroup
\definecolor{BenchBest}{RGB}{200,0,0}
\fontsize{7.5}{9}\selectfont
\setlength{\tabcolsep}{1pt}
\renewcommand{\arraystretch}{1.12}
\begin{tabular*}{\linewidth}{@{}l@{\extracolsep{\fill}}cccccc@{}}
\toprule
            Variant & Proj. & Res. & MUSIQ$\uparrow$ & CLIP-N$\uparrow$ & VIFF$\uparrow$ & BRISQUE$\downarrow$ \\
\midrule
            (a) SICE label & N/A          & N/A    & 69.14 & 0.697 & 1.973 & 12.46 \\
            (b) Teacher    & $\times$     & N/A    & 69.93 & 0.704 & 2.003 & 12.21 \\
            (c) Teacher    & $\checkmark$ & Low    & 69.78 & 0.706 & 1.965 & 12.42 \\
\midrule
            (d) \textbf{MELD} & $\checkmark$ & Native & \textcolor{BenchBest}{\textbf{70.33}} & \textcolor{BenchBest}{\textbf{0.717}} & \textcolor{BenchBest}{\textbf{2.017}} & \textcolor{BenchBest}{\textbf{12.01}} \\
\bottomrule
\end{tabular*}
\endgroup
\end{minipage}%
    }
\end{table}

\begin{table}[!tbp]
    \centering
    \caption{Ablation of network architecture. Output and Semantic denote the output space and the semantic features of the grid predictor, respectively. Spatial grid has no luminance dimension, and (2$\times$) doubles the base channel width. The $\Delta E_{00}$ values are computed only on SICE, and the best results are shown in bold red.}
    \label{tab:ablation_network}
    \resizebox{\columnwidth}{!}{%
        \begin{minipage}{3.25in}
            \fontencoding{OT1}\fontfamily{ptm}\selectfont
            \begingroup
            \definecolor{BenchBest}{RGB}{200,0,0}
            \fontsize{7.5}{9}\selectfont
            \setlength{\tabcolsep}{1pt}
            \renewcommand{\arraystretch}{1.12}
            \begin{tabular*}{\linewidth}{@{}l@{\extracolsep{\fill}}cccccc@{}}
            \toprule
            \multirow{2}{*}[-3pt]{} & \multirow{2}{*}[-3pt]{Output} & \multirow{2}{*}[-3pt]{Semantic} & \multicolumn{3}{c}{PSNR$\uparrow$} & $\Delta E_{00}\downarrow$ \\
            \cmidrule(lr){4-6}\cmidrule(l){7-7}
             & & & SICE & MEFLUT & MEFB & SICE \\
            \midrule
            (a) & Weights      & CLIP & 19.91 & 22.45 & 20.57 & 10.40 \\
            (b) & Global LUT   & CLIP & 19.91 & 22.10 & 20.45 & 9.24 \\
            (c) & Spatial grid & CLIP & 21.63 & 23.50 & 21.99 & 7.83 \\
            \midrule
            (d) & Joint grid   & None & 20.48 & 22.85 & 21.07 & 9.08 \\
            (e) & Joint grid   & None (2$\times$) & 20.76 & 23.09 & 21.35 & 8.77 \\
            (f) & Joint grid   & ImageNet & 21.50 & 23.61 & 22.10 & 8.02 \\
            \midrule
            \textbf{MELD} & Joint grid  & CLIP & \textcolor{BenchBest}{\textbf{21.86}} & \textcolor{BenchBest}{\textbf{23.73}} & \textcolor{BenchBest}{\textbf{22.21}} & \textcolor{BenchBest}{\textbf{7.71}} \\
            \bottomrule
            \end{tabular*}
            \endgroup
        \end{minipage}%
    }
\end{table}

\noindent\textbf{Joint-exposure grids.} Variants (a) to (c) in \cref{tab:ablation_network} predict only fusion weights, replace the grids with a global LUT, and keep the spatial grids but remove luminance guidance, respectively. Variant (a) has the largest color difference among all variants, indicating that a weighted combination of input pixels alone struggles to fit the target colors. Variant (b) has the lowest PSNR on MEFLUT and MEFB. With spatial variation restored, (c) substantially narrows the gap to MELD but consistently trails it on all three datasets.

\noindent\textbf{Semantic-aware prediction.} Variants (d) to (f) in \cref{tab:ablation_network} keep the joint-exposure grids unchanged. Variant (d) removes the frozen CLIP features and keeps only the photometric encoder. Variant (e) doubles the width of the predictor on top of (d). Variant (f) replaces the CLIP features with a ResNet-50~\cite{he2016resnet} pretrained on ImageNet~\cite{deng2009imagenet}. Variant (d) yields clearly lower PSNR than MELD on all three test sets, together with a clearly larger color difference. Variant (e) is only slightly better than (d) after widening and still falls clearly behind MELD, indicating that the gap does not stem from insufficient predictor capacity but from the lack of semantic information provided by pretrained features. Although (f) introduces pretrained features, these features are supervised only by ImageNet object categories and lack the scene and appearance information that CLIP learns through image-text alignment. As a result, (f) is worse than MELD on all four metrics, with the largest gap on SICE.

\begin{figure}[!tbp]
    \centering
    \includegraphics[width=\columnwidth]{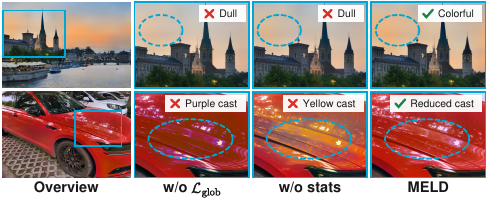}
    \caption{Qualitative comparison of appearance constraints. The top row shows a sunset from SICE and the bottom row shows a car hood from MEFLUT. Models in the same row differ only in their loss configuration. The left column shows the full images of MELD, cyan boxes mark the zoomed-in regions, and dashed ellipses highlight regions with noticeable color differences.}
    \label{fig:ablation_loss}
\end{figure}

\noindent\textbf{Training losses.} Variants (a) to (e) in \cref{tab:ablation_loss} remove individual losses or random scene-window sampling. Removing the crop perceptual loss $\mathcal{L}_{\mathrm{LPIPS}}$ in (a) increases LPIPS and decreases MUSIQ on all three test sets. Removing the PatchGAN adversarial loss $\mathcal{L}_{\mathrm{adv}}$ in (b) decreases both MUSIQ and LIQE on all three test sets. Removing the global loss $\mathcal{L}_{\mathrm{glob}}$ in (c) decreases PSNR on all three test sets and makes the colorfulness deviate further from the target. Removing only its contrast and colorfulness matching terms in (d) lowers both the CLIP-Col. and CLIP-Con. scores. Two examples are shown in \cref{fig:ablation_loss}. In the SICE sunset, the orange of the sky clearly fades in both (c) and (d). On the MEFLUT car hood, the reflection in (c) turns purplish, while (d) shows a yellow cast. MELD retains the warm tones of the sunset and reduces the color cast on the car hood. Finally, (e) fixes the scene window to the entire input, so each training scene appears under only one framing. As a result, PSNR drops on all three test sets and the mean luminance deviation increases. Random scene windows vary the scene extent and position in each iteration, providing more diverse training views.

\begin{table}[!tbp]
    \centering
    \caption{Ablation of losses and training sampling. Each group compares the model without the corresponding component (w/o) with MELD on the metrics that component targets, and stats denotes the contrast and colorfulness matching terms in $\mathcal{L}_{\mathrm{glob}}$. Values of $|\Delta C|$ and $|\Delta Y|$ are scaled by 100, and better results are shown in bold red.}
    \label{tab:ablation_loss}
    \resizebox{\columnwidth}{!}{%
        \begin{minipage}{3.25in}
            \fontencoding{OT1}\fontfamily{ptm}\selectfont
            \begingroup
            \definecolor{BenchBest}{RGB}{200,0,0}
            \fontsize{7.5}{9}\selectfont
            \setlength{\tabcolsep}{1pt}
            \renewcommand{\arraystretch}{1.12}
            \begin{tabular*}{\linewidth}{@{}l@{\extracolsep{\fill}}cccccc@{}}
            \toprule
            \multirow{2}{*}[-3pt]{Metric} & \multicolumn{2}{c}{SICE} & \multicolumn{2}{c}{MEFLUT} & \multicolumn{2}{c}{MEFB} \\
            \cmidrule(lr){2-3}\cmidrule(lr){4-5}\cmidrule(l){6-7}
             & w/o & \textbf{MELD} & w/o & \textbf{MELD} & w/o & \textbf{MELD} \\
            \midrule
            \multicolumn{7}{@{}l}{(a) w/o $\mathcal{L}_{\mathrm{LPIPS}}$} \\
            LPIPS$\downarrow$ & 0.137 & \textcolor{BenchBest}{\textbf{0.127}} & 0.130 & \textcolor{BenchBest}{\textbf{0.115}} & 0.120 & \textcolor{BenchBest}{\textbf{0.110}} \\
            MUSIQ$\uparrow$ & 69.91 & \textcolor{BenchBest}{\textbf{70.61}} & 67.41 & \textcolor{BenchBest}{\textbf{68.64}} & 66.95 & \textcolor{BenchBest}{\textbf{67.34}} \\
            \midrule
            \multicolumn{7}{@{}l}{(b) w/o $\mathcal{L}_{\mathrm{adv}}$} \\
            MUSIQ$\uparrow$ & 69.92 & \textcolor{BenchBest}{\textbf{70.61}} & 68.40 & \textcolor{BenchBest}{\textbf{68.64}} & 67.01 & \textcolor{BenchBest}{\textbf{67.34}} \\
            LIQE$\uparrow$ & 3.531 & \textcolor{BenchBest}{\textbf{3.604}} & 3.765 & \textcolor{BenchBest}{\textbf{3.810}} & 3.875 & \textcolor{BenchBest}{\textbf{3.948}} \\
            \midrule
            \multicolumn{7}{@{}l}{(c) w/o $\mathcal{L}_{\mathrm{glob}}$} \\
            PSNR$\uparrow$ & 21.56 & \textcolor{BenchBest}{\textbf{21.86}} & 23.66 & \textcolor{BenchBest}{\textbf{23.73}} & 22.15 & \textcolor{BenchBest}{\textbf{22.21}} \\
            $|\Delta C|\downarrow$ & 2.51 & \textcolor{BenchBest}{\textbf{2.25}} & 1.91 & \textcolor{BenchBest}{\textbf{1.79}} & 2.88 & \textcolor{BenchBest}{\textbf{2.66}} \\
            \midrule
            \multicolumn{7}{@{}l}{(d) w/o stats} \\
            CLIP-Col.$\uparrow$ & 0.210 & \textcolor{BenchBest}{\textbf{0.229}} & 0.287 & \textcolor{BenchBest}{\textbf{0.290}} & 0.352 & \textcolor{BenchBest}{\textbf{0.360}} \\
            CLIP-Con.$\uparrow$ & 0.099 & \textcolor{BenchBest}{\textbf{0.111}} & 0.104 & \textcolor{BenchBest}{\textbf{0.106}} & 0.150 & \textcolor{BenchBest}{\textbf{0.158}} \\
            \midrule
            \multicolumn{7}{@{}l}{(e) w/o random window} \\
            PSNR$\uparrow$ & 21.56 & \textcolor{BenchBest}{\textbf{21.86}} & 23.51 & \textcolor{BenchBest}{\textbf{23.73}} & 22.08 & \textcolor{BenchBest}{\textbf{22.21}} \\
            $|\Delta Y|\downarrow$ & 3.98 & \textcolor{BenchBest}{\textbf{3.30}} & 2.71 & \textcolor{BenchBest}{\textbf{2.26}} & 3.73 & \textcolor{BenchBest}{\textbf{3.46}} \\
            \bottomrule
            \end{tabular*}
            \endgroup
        \end{minipage}%
    }
\end{table}

\begin{figure}[!tbp]
    \centering
    \includegraphics[width=0.9\columnwidth]{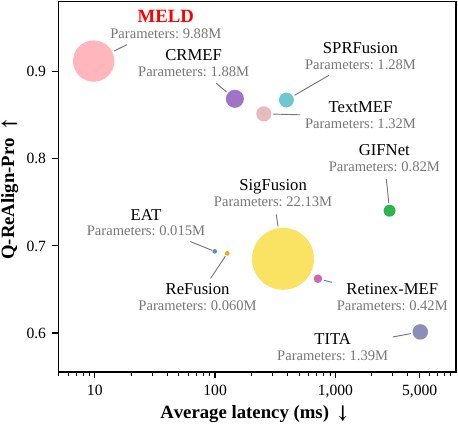}
    \caption{Quality and efficiency comparison on SICE. The vertical axis shows Q-ReAlign-Pro (Q-RA), the horizontal axis shows the average latency at a long side of 1024 pixels (log scale), and the bubble area is proportional to the number of loaded parameters.}
    \label{fig:efficiency}
\end{figure}

\subsection{Efficiency Analysis}
\label{subsec:efficiency}

MELD and nine baselines process 10 exposure pairs from SICE with a batch size of 1 on the same RTX 3090 (24 GB). Timing starts from decoded RGB exposure pairs on the CPU and ends when the final RGB result is obtained on the CPU, excluding file I/O and model loading. Details and MEFLUT timings are in the supplementary material.

\noindent\textbf{Quality and efficiency.} We jointly compare Q-RA on SICE, latency at a long side of 1024 pixels, and parameter count in \cref{fig:efficiency}. MELD achieves the highest Q-RA together with the lowest latency, about an order of magnitude faster than EAT, the fastest of the nine baselines. MELD has more parameters than most baselines, with most parameters in the frozen CLIP encoder. However, both feature extraction and grid prediction are performed on $256\times256$ thumbnails, and the large teacher model is not involved in inference. Parameter count therefore does not determine full-image latency. Using pretrained features on fixed-size thumbnails retains the benefit of semantic information while avoiding feature computation at high resolution.

\noindent\textbf{Resolution scaling.} We further compare latency at different input resolutions in \cref{tab:efficiency}. MELD is the fastest at every resolution. As the long side increases from 1024 to 4096 pixels, the runtime of EAT grows roughly in proportion to the number of pixels, whereas that of MELD grows much more slowly. This is because the grid prediction network always runs on fixed-size thumbnails, so a larger input only adds the cost of resizing, per-pixel rendering, and data transfer. On the original images with an average of 22.66 MP, all nine other methods fail because of insufficient GPU memory or exceeding operator indexing limits, while MELD completes the processing, averaging 151.73 ms per scene.

\begin{table}[!tbp]
    \centering
    \caption{Average end-to-end latency (ms) on 10 SICE scenes at different input resolutions. Columns 1024, 2048, and 4096 denote the long side of the input, and Native denotes the original images (22.66 MP on average). OOM indicates insufficient GPU memory, and IDX indicates exceeding the 32-bit indexing range of operators. The best and second-best results are shown in bold red and underlined blue, respectively.}
    \label{tab:efficiency}
    \resizebox{\columnwidth}{!}{%
        \begin{minipage}{3.25in}
            \centering
            \fontencoding{OT1}\fontfamily{ptm}\selectfont
            \begingroup
            \definecolor{BenchBest}{RGB}{200,0,0}
            \definecolor{BenchSecond}{RGB}{0,0,200}
            \fontsize{7.5}{9}\selectfont
            \setlength{\tabcolsep}{8pt}
            \renewcommand{\arraystretch}{1.12}
            \begin{tabular}{@{\hspace{3pt}}lcccc@{\hspace{3pt}}}
            \toprule
            \textbf{Method} & \textbf{1024} & \textbf{2048} & \textbf{4096} & \textbf{Native} \\
            \midrule
            TextMEF & 253.66 & 1038.94 & OOM & OOM \\
            Retinex-MEF & 715.07 & 2870.92 & OOM & OOM \\
            GIFNet & 2814.56 & OOM & OOM & IDX \\
            EAT & \textcolor{BenchSecond}{\underline{99.33}} & \textcolor{BenchSecond}{\underline{385.67}} & \textcolor{BenchSecond}{\underline{1626.95}} & OOM \\
            SigFusion & 366.44 & 1385.49 & OOM & IDX \\
            TITA & 5063.62 & OOM & OOM & OOM \\
            CRMEF & 145.93 & 602.08 & OOM & OOM \\
            SPRFusion & 391.35 & OOM & OOM & OOM \\
            ReFusion & 126.04 & 506.74 & OOM & OOM \\
            \midrule
            \textbf{MELD} & \textcolor{BenchBest}{\textbf{9.80}} & \textcolor{BenchBest}{\textbf{21.04}} & \textcolor{BenchBest}{\textbf{67.70}} & \textcolor{BenchBest}{\textbf{151.73}} \\
            \bottomrule
            \end{tabular}
            \endgroup
        \end{minipage}%
    }
\end{table}

\vspace{5.1pt}
\section{Conclusion}
\label{sec:conclusion}

In this paper, we present MELD, a multi-exposure image fusion framework that improves both fusion quality and inference efficiency by decoupling the appearance and content of the fused image. Large-Model Teacher Projection projects the teacher reference onto the joint-exposure grid space and re-renders it at native resolution, yielding pixel-aligned supervision without manual selection or refinement. The Semantic-Aware Grid Predictor combines photometric and semantic features on a thumbnail to predict grids for native-resolution affine rendering. Since grid prediction runs only on fixed-size thumbnails and each output pixel remains an affine transform of the co-located input pixels, MELD scales efficiently to high resolution while preserving source image details. Experiments show that MELD produces fused results with balanced exposure and natural colors on SICE, MEFLUT, and the unseen MEFB, and efficiently processes high-resolution images.

{
    \small
    \bibliographystyle{ieeenat_fullname}
    \bibliography{main}
}

\clearpage
\maketitlesupplementary
\pdfbookmark[0]{Supplementary Material}{supplement}
\appendix
\setcounter{figure}{0}
\setcounter{table}{0}
\renewcommand{\thesection}{S\arabic{section}}
\renewcommand{\thefigure}{S\arabic{figure}}
\renewcommand{\thetable}{S\arabic{table}}
\begin{figure*}[!t]
    \centering
    \includegraphics[width=\textwidth]{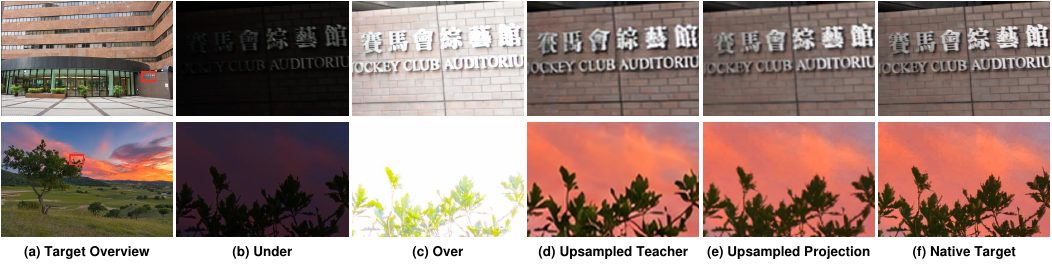}
    \caption{Training target generation for two SICE scenes. (a)~Full native target with the crop marked in red. (b)~Underexposed input. (c)~Overexposed input. (d)~Aligned teacher reference upsampled to native resolution. (e)~Projection rendered from resized inputs and then upsampled. (f)~Target rendered from the original exposures with the same grids.}
    \label{fig:supp-projection}
\end{figure*}

\section{Experimental Details}
\label{sec:supp-details}

\subsection{Data and Implementation Settings}

\noindent\textbf{Data splits.} For training and validation (\cref{tab:supp_splits}), we retain scenes with a teacher reference and a projected target that passes quality control. This leaves 513 of 531 SICE~\cite{cai2018sice} training scenes and 802 of 805 MEFLUT~\cite{jiang2023meflut} training scenes. We hold out 40 of the 513 SICE scenes for validation and train on the remaining 473. MEFB~\cite{zhang2021mefb} is used only for testing.

We use 56 of the 58 SICE test scenes in both evaluations. One scene lacked a teacher reference, and one had too few reliably exposed pixels. In the main comparison, we train and test MELD on the original exposures and use the full MEFLUT and MEFB test sets. Ablations use registered exposures and require reliable targets, excluding two MEFLUT scenes that failed the teacher registration check and three MEFB scenes without a teacher reference. We evaluate all methods on the same scenes within each comparison. Tables~\ref{tab:perceptual-quality} and~\ref{tab:aesthetics-appearance} of the main paper report per-dataset means with the image long side capped at 1024 pixels.

\begin{table}[htbp]
    \centering
    \caption{Number of scenes in each dataset split.}
    \label{tab:supp_splits}
    \small
    \begin{tabular*}{\columnwidth}{@{}l@{\extracolsep{\fill}}rrr@{}}
        \toprule
        Split & SICE & MEFLUT & MEFB \\
        \midrule
        Training                & 473 & 802 & 0 \\
        Validation              &  40 &   0 & 0 \\
        Test set for method comparisons &  56 & 155 & 100 \\
        Test set for ablation studies   &  56 & 153 & 97 \\
        \bottomrule
    \end{tabular*}
\end{table}

\noindent\textbf{Grid fitting.} For each scene, we optimize the two grids with Adam for 1000 steps at a learning rate of 0.01. We set the Cauchy scale to $c=0.05$ and use $\lambda_{\mathrm{fit}}=10$ to weight the smoothness penalty along the spatial and luminance axes.

\noindent\textbf{Student training.} We train MELD for 40000 steps with AdamW, a batch size of 8, and a weight decay of $10^{-4}$. The learning rate follows a cosine schedule from $2\times10^{-4}$ to zero. The discriminator uses Adam with a fixed learning rate of $2\times10^{-4}$ and $(\beta_1,\beta_2)=(0.5,0.999)$. We set the perceptual and adversarial loss weights to $\lambda_{\mathrm{lp}}=0.1$ and $\lambda_{\mathrm{adv}}=0.05$. We resize the training exposures and targets to a long side of 2048 pixels, sample the height and width of each scene window independently and uniformly between 60\% and 100\% of the corresponding image dimension, and apply a horizontal flip with probability 0.5. We use seed 42 and evaluate the final checkpoint at step 40000.

\subsection{Baselines and Evaluation Metrics}

\noindent\textbf{Baseline inputs and outputs.} We use the public implementations and released weights. Two-exposure methods receive the darkest and brightest frames. For Diff-MEF~\cite{xu2026diffmef}, we also provide a scene description based on these two frames. FreeMEF~\cite{qu2026freemef} uses the darkest, middle, and brightest frames. We use the static-scene branches of CRMEF~\cite{liu2024crmef} and SPRFusion~\cite{liu2026sprfusion}, with their internal registration disabled. We reconstruct RGB by combining the output of EAT~\cite{tang2025eat} with weighted averages of the Cb and Cr channels from the two exposures.

\noindent\textbf{Perceptual quality.} We use OneAlign for Q-Align~\cite{wu2024qalign} and the 9B checkpoint for Q-ReAlign-Pro, both in image-quality mode. We use the Mix3 checkpoint for DeQA-Score~\cite{you2025deqa} and the SPAQ-trained ResNet-50 checkpoint for TOPIQ-NR~\cite{chen2024topiq}. For A-FINE~\cite{chen2025afine}, we report the raw no-reference naturalness score (lower is better).

\noindent\textbf{Aesthetics and visual appeal.} NIMA~\cite{talebi2018nima} and TOPIQ-IAA~\cite{chen2024topiq} use AVA-trained VGG16 and Swin models, respectively. The LAION predictor uses CLIP ViT-L/14 features. We compute TMQI's statistical naturalness component~\cite{yeganeh2013tmqi} on luminance and evaluate contrast with the authors' MATLAB implementation of NIQMC~\cite{gu2017niqmc}.

\noindent\textbf{Fusion metrics.} EN measures the entropy of the fused image. VIFF sums the visual information fidelity scores~\cite{sheikh2006vif} computed against the two exposures. $Q_{\mathrm{cb}}$~\cite{chen2009qcb} measures contrast preservation, and $Q_{\mathrm{p}}$~\cite{zhao2007qp} measures feature preservation using phase congruency. For the SICE visual comparison, we compute single-scale MEF-SSIM~\cite{ma2015mefssim} on the common image region shown for all methods. We compute MEF-SSIM using the darkest and brightest exposures for all methods except FreeMEF, for which we use the darkest, middle, and brightest exposures. The heatmaps show one minus the local MEF-SSIM score.

\noindent\textbf{Ablation metrics.} MUSIQ~\cite{ke2021musiq} (KonIQ-10k weights), LIQE~\cite{zhang2023liqe}, and BRISQUE~\cite{mittal2012brisque} score the fused image without a reference. PSNR, LPIPS~\cite{zhang2018lpips}, and CIEDE2000~\cite{sharma2005ciede2000} ($\Delta E_{00}$) use our projected target as the reference. $|\Delta Y|$ and $|\Delta C|$ are the absolute differences from the reference in mean luminance and colorfulness, respectively. CLIP-IQA~\cite{wang2023clipiqa} evaluates each fused image using three pairs of text prompts. For each pair, we report the probability that the model favors natural over synthetic (CLIP-N), colorful over dull (CLIP-Col.), or high contrast over low contrast (CLIP-Con.). Higher values are better for all three.

\subsection{Timing and Parameter Counts}
\label{sec:supp-timing}

\noindent\textbf{End-to-end RGB latency.}
For Sec.~\ref{subsec:efficiency} of the main paper, we time ten SICE exposure pairs at each resolution on one RTX 3090 (24 GB), using four CPU threads and a batch size of one. Timing runs from decoded 8-bit CPU RGB inputs to the 8-bit CPU RGB output, including preprocessing, transfers, fusion, color reconstruction, and quantization. Model loading, disk I/O, and the shared resize to the test resolution are outside the timed interval. We synchronize the GPU at both ends and average three passes over all ten scenes after two warm-up passes.

\noindent\textbf{Parameter count.}
We count all parameters loaded for deployment. Of MELD's 9.88\,M parameters, 8.56\,M belong to the frozen semantic encoder. Inference uses neither the teacher nor the discriminator.

\section{Additional Experiments and Analysis}
\label{sec:supp-additional}

\subsection{Fidelity of the Projected Targets}

\Cref{fig:supp-projection} follows two SICE~\cite{cai2018sice} exposure pairs through target generation. The red boxes in (a) mark the regions shown in (b)--(f). The underexposed inputs (b) leave the brickwork and foliage in deep shadow. The overexposed inputs (c) brighten these regions, washing out some sign strokes and clipping the sky in the tree crop. We resize both exposures to a long side of 1536 pixels before passing them to the teacher. Its upsampled reference (d) has balanced exposure and natural color. Several Chinese characters have altered strokes, and some neighboring leaves merge into smoother silhouettes against the sunset sky.

We fit local affine grids to the teacher reference and use them to fuse the two exposures pixel by pixel. Rendering on the resized inputs recovers the character shapes and leaf outlines seen in the source exposures. In the upsampled projection (e), the lettering and brick joints still look soft, and neighboring leaf tips are hard to distinguish. Applying the same grids to the original exposures yields the pixel-aligned native target (f), which retains the teacher's exposure and color and shows sharper lettering, clearer brick joints, and finer foliage detail.

\begin{figure*}[!t]
    \centering
    \includegraphics[width=0.93644\textwidth]{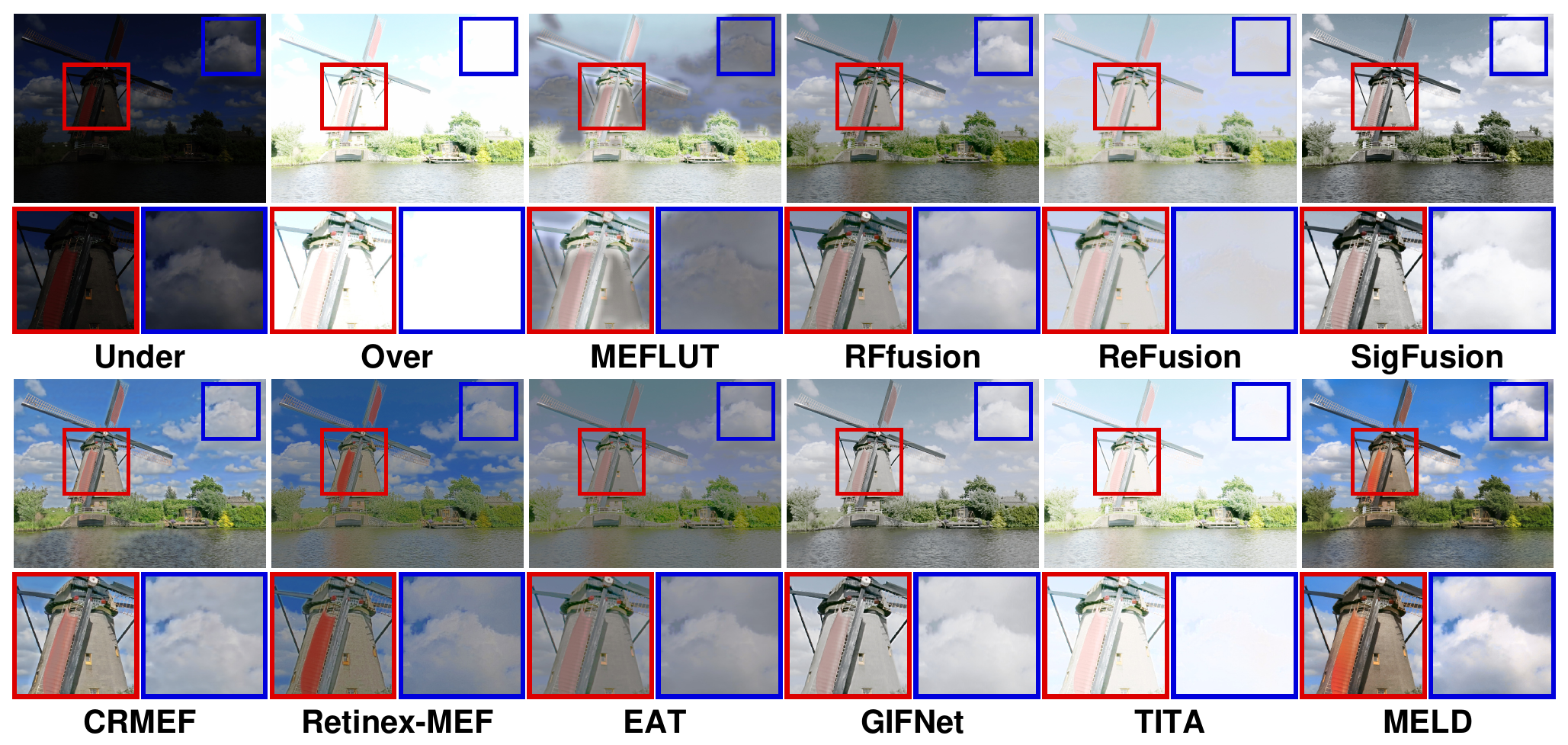}
    \caption{Qualitative comparison for scene~17 from SICE Part~1. Crops show the windmill (red) and clouds (blue).}
    \label{fig:supp-windmill}
\end{figure*}

\begin{figure*}[!t]
    \centering
    \includegraphics[width=0.94051\textwidth]{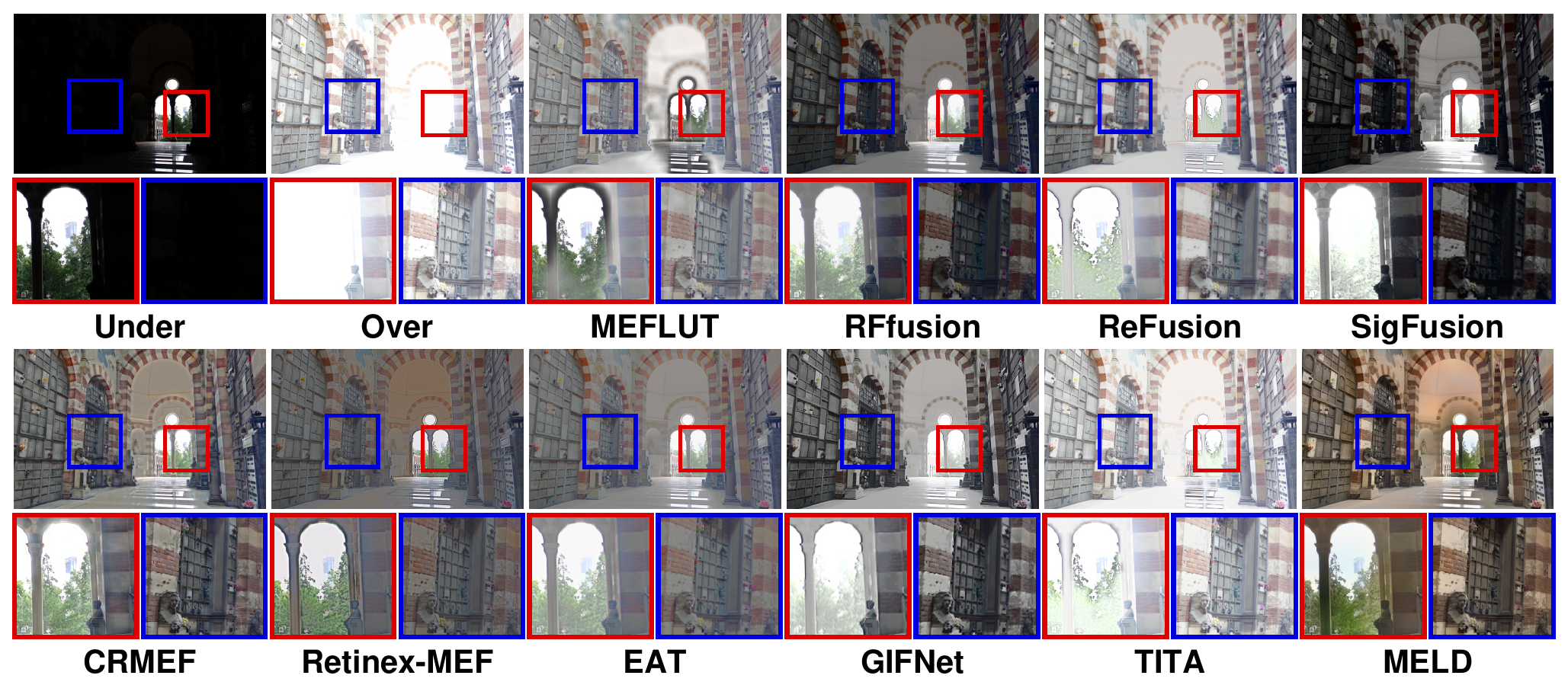}
    \caption{Qualitative comparison for scene~77 from SICE Part~1. Crops show foliage (red) and the stone figure (blue).}
    \label{fig:supp-arcade}
\end{figure*}

\begin{figure*}[!t]
    \centering
    \includegraphics[width=0.94802\textwidth]{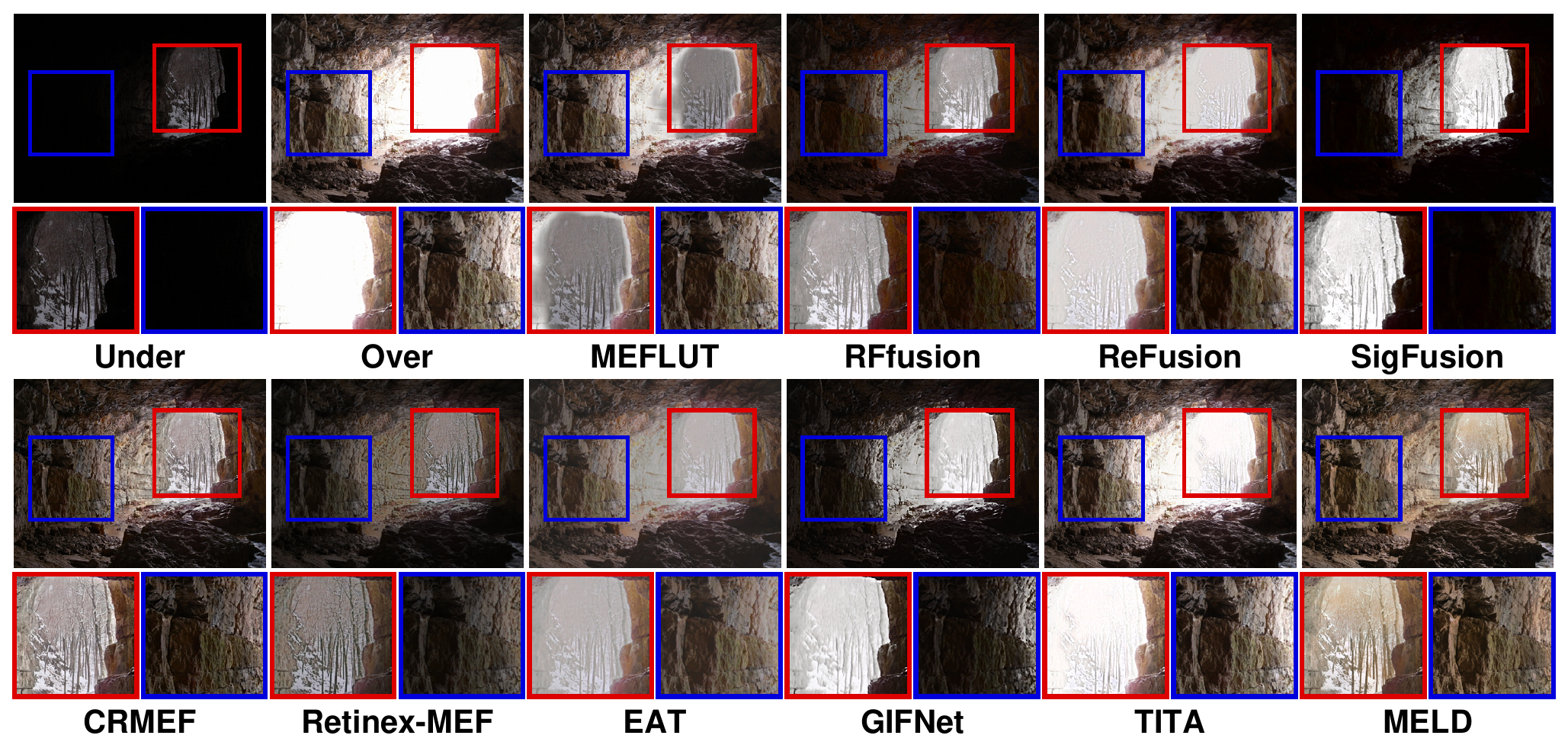}
    \caption{Qualitative comparison for the Cave scene from MEFB. Crops show trees (red) and the shaded rock wall (blue).}
    \label{fig:supp-cave}
\end{figure*}

\subsection{Runtime Comparison with MEFLUT}

We use the official MEFLUT~\cite{jiang2023meflut} implementation. Both methods run in the same software environment on a single RTX~3090. At each resolution, the two methods use the same RGB input and output settings. \Cref{tab:supp-latency} reports the CPU-to-CPU results.

\begin{table}[htbp]
    \centering
    \caption{Mean end-to-end latency (ms) from CPU RGB inputs to CPU RGB output on ten SICE exposure pairs. Long-side resizing preserves the aspect ratio. Better results are shown in bold red.}
    \label{tab:supp-latency}
    \small
    \definecolor{BenchBest}{RGB}{200,0,0}
    \begin{tabular*}{\columnwidth}{@{\extracolsep{\fill}}lrr@{}}
        \toprule
        Input size & MEFLUT & \textbf{MELD} \\
        \midrule
        Long side 1024 & 34.25 & \textcolor{BenchBest}{\textbf{9.80}} \\
        Long side 2048 & 147.75 & \textcolor{BenchBest}{\textbf{21.04}} \\
        Long side 4096 & 899.67 & \textcolor{BenchBest}{\textbf{67.70}} \\
        Native (mean 22.66 MP) & 2110.96 & \textcolor{BenchBest}{\textbf{151.73}} \\
        \bottomrule
    \end{tabular*}
\end{table}

Both methods complete all four resolution settings. At a long side of 1024 pixels, MEFLUT and MELD take 34.25 and 9.80\,ms, respectively. At native resolution, with an average of 22.66\,MP, their latencies rise to 2110.96 and 151.73\,ms. As the resolution increases, the latency of MELD grows much more slowly than that of MEFLUT.

MEFLUT's end-to-end latencies in \cref{tab:supp-latency} are substantially higher than the GPU runtimes reported in its paper~\cite{jiang2023meflut}. We attribute this gap mainly to the timing boundary. Apart from noting whether guided upsampling is included, the MEFLUT paper does not specify which processing stages its timings cover, but in our measurements, approaching the published numbers requires, at a minimum, timing only the GPU fusion stage with all inputs already prepared on the device. In a deployed system, each fusion call starts from decoded images in host memory and must return a displayable RGB image, so input preparation, host--device transfers, and RGB reconstruction occur in every call. Moreover, the compared methods divide their work differently between the CPU and the GPU and across color spaces. Timing only a GPU fusion stage would therefore exclude a different share of the work for each method and introduce a bias of its own. We instead time every method from the same decoded RGB inputs on the CPU to the same fused RGB output on the CPU, so that all methods are measured between identical start and end points. The main paper applies this unified protocol to all efficiency comparisons. We report MEFLUT here because relating its latencies to the published runtimes requires the above discussion of timing boundaries, so the main paper's efficiency claims refer to its nine baselines. With MEFLUT included, MELD remains the fastest method at every resolution, and its advantage over MEFLUT grows to 13.9$\times$ at native resolution.

\subsection{Additional Qualitative Comparisons}
\label{sec:supp-qualitative}

To complement the qualitative comparison in the main paper, we show two additional SICE~\cite{cai2018sice} test scenes and one MEFB~\cite{zhang2021mefb} scene. We compare MELD with MEFLUT~\cite{jiang2023meflut}, RFfusion~\cite{wang2025rffusion}, ReFusion~\cite{bai2025refusion}, SigFusion~\cite{wang2026sigfusion}, CRMEF~\cite{liu2024crmef}, Retinex-MEF~\cite{bai2025retinexmef}, EAT~\cite{tang2025eat}, GIFNet~\cite{cheng2025gifnet}, and TITA~\cite{hu2025tita}, all of which receive the same underexposed and overexposed inputs. We use the official RFfusion implementation, whose inference script saves a single-channel grayscale image. As with EAT, we use this image as the Y channel and reconstruct RGB using weighted averages of the Cb and Cr channels from the two exposures. The colored boxes mark the same two regions for every method in each scene.

In \cref{fig:supp-windmill}, ReFusion and TITA wash out the red blade and nearly erase the clouds, while RFfusion, EAT, and GIFNet render the scene with muted colors and low contrast. MEFLUT produces dark halos around the windmill and in the sky, Retinex-MEF oversaturates the sky and flattens the clouds into patches, and SigFusion renders the sky almost white. CRMEF keeps the blade and the clouds but with weaker color. MELD retains the red blade, the dark beams near the top of the tower, and the cloud contours against the blue sky. In \cref{fig:supp-arcade}, MEFLUT surrounds the arch with a dark halo, and RFfusion gives the interior a\vadjust{\vfil\penalty-10000} cool cast. ReFusion, SigFusion, GIFNet, and TITA wash out the foliage beyond the arch, and SigFusion also leaves the stone figure in deep shadow. CRMEF, Retinex-MEF, and EAT keep both regions visible but with lower contrast. MELD retains the greenery near the opening without a halo and clearly shows both the figure and the joints between the surrounding stone blocks.

In \cref{fig:supp-cave}, MEFLUT covers the opening with a gray veil, and ReFusion, EAT, GIFNet, and TITA wash out the trees outside. SigFusion leaves the shaded rock wall almost black, and RFfusion and GIFNet also render it dark. CRMEF and Retinex-MEF retain the trees but leave the rock wall dim, and Retinex-MEF also flattens its texture. MELD retains the slender trunks and branches at the opening while bringing out texture in the shaded rock wall. As MEFB is not used for training, this scene also suggests that MELD generalizes to unseen data.

\end{document}